%% file: ReTranDrive.tex
\documentclass{article} 
\usepackage{iclr2027_conference,times}

\input{math_commands.tex}

\usepackage{hyperref}
\usepackage{url}
\usepackage{booktabs}
\usepackage{graphicx}
\usepackage{float}
\usepackage{makecell}
\usepackage{multirow}
\usepackage{caption}
\usepackage{subcaption}
\usepackage[table]{xcolor}
\usepackage{xcolor}

\title{ReTranDrive: A Reinforced Transition-Aware Framework for Vision-Language-Action Autonomous Driving}

\author{
  \textbf{Rongjing Wang}$^{1,2}$,
  \textbf{Ji Song}$^{2}$\thanks{Project Leader.}\thanks{Corresponding author: \texttt{songji@qianli-drive.com}.},\quad
  \textbf{Hao Chen}$^{2}$,
  \textbf{Yanghui Lin}$^{2}$, \\
  \textbf{Liang Zheng}$^{2}$,
  \textbf{Chong Zhao}$^{2}$,
  \textbf{Feiyang Tan}$^{2}$ \\[6pt]
  $^{1}$East China University of Science and Technology, China \\
  $^{2}$Afari Intelligent Drive, China
}

\iclrfinalcopy 
\begin{document}

\maketitle

\begin{abstract}
Autonomous driving policies are commonly optimized by evaluating the quality of each predicted plan in isolation, despite being executed through continuous replanning. This formulation overlooks a distinct aspect of sequential decision-making: the quality of transitions between consecutive plans. As a result, a planner can produce individually high-quality trajectories while exhibiting unstable behavior over time, repeatedly altering its intended motion without a corresponding change in the scene. The missing ingredient is an explicit objective over inter-plan transitions, capturing whether successive predictions evolve coherently with the changing scene rather than merely optimizing each plan in isolation. We present ReTranDrive, which defines this objective by shifting the optimization target from single-step planning quality to sequential execution coherence: scoring a plan against the current observation alone becomes a transition-aware formulation over consecutive plan pairs. Applied to a VLM-conditioned diffusion planner as a differentiable term during imitation and a simulator-verifiable reward during reinforcement, it regularizes only those inter-plan changes not warranted by scene evolution rather than enforcing unconditional temporal consistency. To resolve the credit-assignment challenge inherent in pairwise scoring, we introduce an asymmetric scheme that assigns inconsistency strictly to the decision responsible for it. On the NAVSIM benchmark, ReTranDrive attains a state-of-the-art EPDMS of 90.94 under the extended metric and a PDMS of 94.40, reaching 99.58\% of human driving performance. Code is available at \url{https://github.com/AFARI-Research/ReTranDrive}.
\end{abstract}

\section{INTRODUCTION}

The planning objective in end-to-end driving has evolved from single-trajectory regression \citep{hu2023planning,jiang2023vad}, through multi-modal generation with diffusion and flow models \citep{liao2025diffusiondrive,xing2025goalflow}, to semantic conditioning with vision-language models \citep{xiong2026recogdrive}. Each step broadened what a single decision can express, yet all define the objective over one decision at a time: a plan is generated and scored from the current observation alone, and its relation to the plan committed a step earlier is left unconstrained. Driving, however, unfolds as a sequence of such decisions, and behavior quality depends as much on how consecutive plans relate as on the merit of any individual one.

Bringing the world knowledge and reasoning of Vision-Language Models into the planner \citep{mao2023gpt,tian2024drivevlm,hwang2024emma,sima2024drivelm} has produced VLA planners that inject semantics at different stages: some emit high-level commands or textual trajectories that steer a downstream policy \citep{jiang2026senna,fu2025orion}, some fuse VLM features with perception representations before a shared action head \citep{wang2024omnidrive}, and others condition a generative trajectory decoder on VLM hidden states \citep{xiong2026recogdrive}. What none of them alters is the objective, which still rewards each plan on its own, so richer per-frame semantics sharpen individual decisions without making consecutive plans coherent. In contrast, ReTranDrive leaves per-frame semantics to these planners and instead shifts their optimization objective from single-step planning quality to sequential execution coherence.

Sequential execution coherence, however, cannot be imposed by a fixed rule. The remedies that sequential control has long relied on, whether they regularize consecutive plans, average overlapping predictions, or hard-code hysteresis, are inference-time heuristics that stabilize behavior only by anchoring it to the policy's own past output. Each therefore trades away the decisive maneuvers that safety sometimes demands, leaving the policy overly conservative and slow to act. What is missing is a learned criterion for when a prior decision should be honored and when it should be overturned. Such a criterion is unattainable by imitation, since expert logs record only the trajectory a driver executed and never the alternatives weighed and discarded, so the supervision that would separate a warranted change from an unwarranted one is absent by construction. This points to reinforcement learning, in which a planner is rewarded for the coherence of the transitions it actually generates rather than for matching a fixed expert target \citep{jiang2025alphadrive,gao2026rad,huang2025gen}.

Motivated by this analysis, we present \textbf{ReTranDrive}, a reinforced transition-aware framework for VLA-based planning that introduces a reference-based transition objective in place of the single-step scoring of each plan. The objective treats the plan from the preceding observation as a reference and quantifies the transition from it to the current prediction, recasting single-frame trajectory scoring as an assessment of sequential execution coherence. We embed this objective into a VLM-conditioned diffusion planner in two complementary forms, a differentiable term during imitation and a simulator-verifiable reward during reinforcement, so that the planner jointly optimizes single-step planning quality and sequential execution coherence, selectively regularizing unnecessary plan transitions rather than indiscriminately enforcing temporal consistency across consecutive predictions. 

We evaluate ReTranDrive on the NAVSIM navtest benchmark \citep{dauner2024navsim}. It attains a state-of-the-art EPDMS of 90.94 under the NAVSIM-v2 extended metric and a PDMS of 94.40 under the v1 metric, reaching 99.58\% of human driving performance, along with improved continuity across consecutive plans. Our contributions are threefold:

\begin{itemize}
\item We propose ReTranDrive, a reinforced transition-aware framework for VLA-based planning that shifts the optimization objective from single-step planning quality to sequential execution coherence, addressing a mismatch between single-step planning and the sequential nature of driving, obscured both by per-frame evaluation and by conditioning that excludes the previous decision.
\item We propose a reference-based transition objective, realized during imitation as a differentiable term and during diffusion-policy reinforcement as a direct, simulator-verifiable reward, with a credit-assignment design that charges an inconsistency to the decision responsible for it rather than penalizing change unconditionally.
\item We conduct extensive experiments on NAVSIM, where ReTranDrive achieves a state-of-the-art EPDMS of 90.94 and a competitive PDMS of 94.40, and provide analyses isolating the effect of transition-aware optimization.
\end{itemize}

\section{RELATED WORK}
\subsection{End-to-End and Vision-Language-Action Planning}

End-to-end driving unifies perception and planning into a single differentiable pipeline that regresses future trajectories from raw sensors. Discriminative planners such as UniAD \citep{hu2023planning} and VAD \citep{jiang2023vad} couple the two stages efficiently, but their deterministic regression tends toward a single averaged mode and struggles to capture behavioral multi-modality; probabilistic and generative formulations \citep{chen2024vadv2,chitta2022transfuser} partially relax this rigidity. To cope with long-tail events that geometry alone cannot resolve, a growing body of work injects the world knowledge of Vision-Language Models into the stack. These vision-language-action (VLA) planners differ mainly in where semantics enter: some emit high-level commands or textual trajectories that steer a downstream policy \citep{mao2023gpt,tian2024drivevlm,hwang2024emma,jiang2026senna,fu2025orion}, some fuse VLM features with perception representations before a shared action head \citep{wang2024omnidrive}, and others condition a generative trajectory decoder on VLM hidden states \citep{xiong2026recogdrive}. Instead of adding another semantic injection point, ReTranDrive optimizes directly for sequential execution coherence.

\subsection{Diffusion-based Planning and Policy Reinforcement}

Diffusion models, originally developed for generative modeling \citep{ho2020denoising} and visuomotor control \citep{chi2025diffusion}, have become a strong paradigm for multi-modal trajectory generation. DiffusionDrive \citep{liao2025diffusiondrive}, GoalFlow \citep{xing2025goalflow}, and Diffusion Planner \citep{zheng2025diffusion} recast planning as a denoising process, producing smooth and diverse trajectories that outperform one-shot regression. The sub-optimality that behavior cloning inherits from expert demonstrations has since motivated a turn to reinforcement learning: AlphaDrive \citep{jiang2025alphadrive} applies GRPO over discrete meta-actions, RAD \citep{gao2026rad} trains a policy in a photorealistic 3DGS environment, and Gen-Drive \citep{huang2025gen} couples diffusion generation with a learned reward model. ReCogDrive \citep{xiong2026recogdrive} likewise drives a VLM-conditioned diffusion planner with a per-frame simulator reward. In every case, however, the reward is computed on a single trajectory in isolation, so the optimizer is never informed about, and thus cannot improve, sequential execution coherence.

\subsection{Sequential Coherence and Decision Commitment}
Sequential control has long kept consecutive plans in agreement through fixed, inference-time corrections: receding-horizon optimizers are warm-started from the previous solution, action-chunking policies with temporal ensembling \citep{zhao2023learning,black2024pi_0} average overlapping predictions, and production stacks impose hand-tuned hysteresis on mode switches. These mechanisms are heuristic and operate outside the learned policy. A parallel line of work instead conditions the planner on its historical plan as an additional input \citep{song2025momentum}; while this alters what the model observes, the training objective itself remains per-frame. Rather than relying on fixed rules or historical conditioning, ReTranDrive departs from both paradigms by directly learning the criterion for when a prior decision should be honored or overturned, through a reference-based transition reward and diffusion-policy reinforcement.

\section{PRELIMINARIES}
\label{sec:preliminaries}
\textbf{Problem Definition and Multi-Frame Notation.}
We cast trajectory planning as a recurring decision process. At each planning step $k$, the ego vehicle receives an observation $O_k=(\mathcal{I}_k, S_k, \ell_k)$ comprising multi-view camera images $\mathcal{I}_k$, ego status $S_k$ (e.g., velocity and acceleration), and a navigation command $\ell_k$, and predicts a future trajectory
\begin{equation}
Y_k=\{y_k^{0}, y_k^{1}, \ldots, y_k^{T-1}\}, \qquad y_k^{t}\in\mathbb{R}^{3},
\end{equation}
of $T$ waypoints spaced by a fixed interval $\Delta t_{\mathrm{sample}}$, where each $y_k^{t}$ stacks the planar position and heading at the $t$-th future step. A planner is a policy $Y_k\sim\pi_\theta(\cdot\mid O_k)$.

Because the vehicle replans continually, consecutive steps are not independent: the plan $Y_{k-1}$ committed at the previous step and the current plan $Y_k$ span overlapping horizons. With an inter-step interval $\Delta t_{\mathrm{obs}}$ and waypoint spacing $\Delta t_{\mathrm{sample}}$, the two plans are offset by
\begin{equation}
s=\frac{\Delta t_{\mathrm{obs}}}{\Delta t_{\mathrm{sample}}}
\end{equation}
future steps, so the tail of $Y_{k-1}$ and the head of $Y_k$ describe the same absolute time interval. We isolate this shared segment as
\begin{equation}
Y_k^{\mathrm{ov}}=\{y_k^{t}\}_{t=0}^{\,T-s-1}, \qquad Y_{k-1}^{\mathrm{ov}}=\{y_{k-1}^{t}\}_{t=s}^{\,T-1},
\end{equation}
so that $y_k^{t}$ and $y_{k-1}^{\,t+s}$ predict the ego state at the same physical time. Comparing $Y_{k-1}^{\mathrm{ov}}$ with $Y_k^{\mathrm{ov}}$ therefore measures how the current decision revises the one committed a step earlier over their shared horizon, rather than contrasting two unrelated trajectories. ReTranDrive is defined on exactly this segment.

\textbf{Diffusion Action Expert.}
We realize the policy $\pi_\theta$ as a conditional diffusion model over trajectories, following recent diffusion planners \citep{ho2020denoising,liao2025diffusiondrive,xiong2026recogdrive}. Writing $x_0:=Y_k$ and dropping $k$ where unambiguous, a forward Markov process gradually corrupts $x_0$ into $x_1,\ldots,x_N$ with Gaussian noise, and the expert learns to reverse it. A trajectory is generated from $x_N\sim\mathcal{N}(0,I)$ through $N$ Gaussian denoising steps
\begin{equation}
\pi_\theta(x_{i-1}\mid x_i, c)=\mathcal{N}\!\big(x_{i-1};\ \mu_\theta(x_i,i,c),\ \sigma_i^{2} I\big),
\end{equation}
conditioned on a context $c$ obtained from $O_k$. The probability the policy assigns to a trajectory then factorizes over its denoising chain,
\begin{equation}
\log\pi_\theta(x_{0:N}\mid c)=\log p(x_N)+\sum_{i=1}^{N}\log\pi_\theta(x_{i-1}\mid x_i, c),
\end{equation}
a decomposition we exploit during reinforcement fine-tuning. 

\textbf{Group-Relative Policy Optimization.}
To improve the expert beyond imitation, we fine-tune it with a group-relative policy gradient \citep{jiang2025alphadrive,xiong2026recogdrive}. For an observation $O_k$, a group of $K$ trajectories $\{Y_k^{(g)}\}_{g=1}^{K}$ is sampled from the current policy, and each draw yields a deployed trajectory with a scalar simulator reward $r_g$. A value-free advantage is obtained by centering the reward within the group,
\begin{equation}
A_g=r_g-\bar r, \qquad \bar r=\frac{1}{K}\sum_{h=1}^{K} r_h,
\end{equation}
and the policy is updated to raise the likelihood of above-average draws; combined with the chain factorization above, this signal reaches every denoising step.

\section{METHODOLOGY}\label{sec:methodology}
\begin{figure}[tb]
  \centering
  \includegraphics[width=\linewidth]{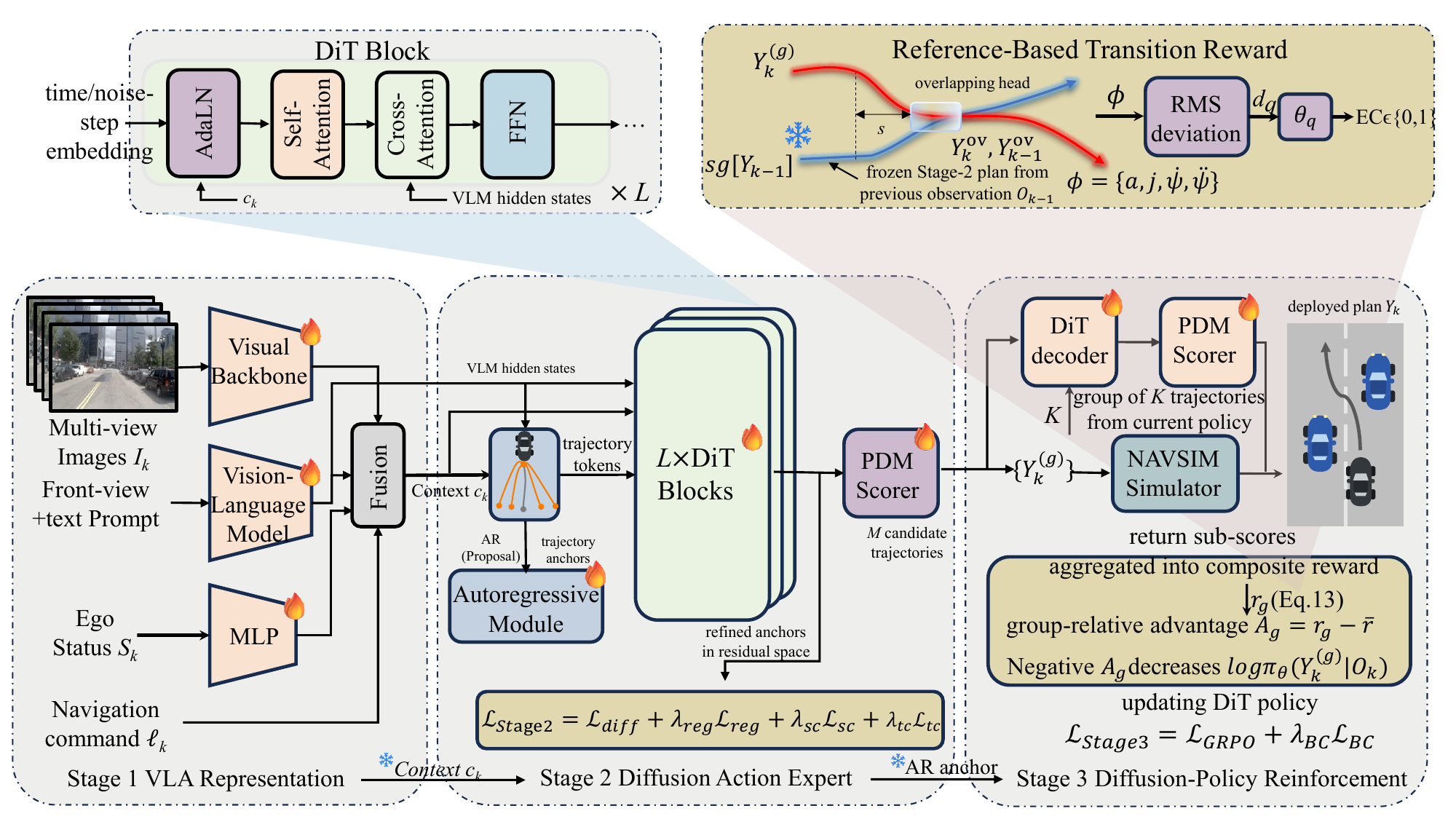}
  \caption{Overview of ReTranDrive. A VLA-conditioned diffusion planner trained in three stages: VLA representation, a diffusion action expert learned by imitation, and diffusion-policy reinforcement driven by a reference-based transition reward that scores the current plan against the frozen previous plan for sequential execution coherence.}
  \label{fig:retrandrive_overview}
\end{figure}

\textbf{Overview.} In this section, we present the overall framework and training paradigm of ReTranDrive (Figure~\ref{fig:retrandrive_overview}), which pairs a VLA-conditioned diffusion planner with a three-stage training scheme. First, we adapt a vision-language model into a VLA representation that encodes each multi-view observation, together with the ego status, into the semantic and geometric context a plan requires. Second, we train a diffusion action expert on this representation by imitation, augmenting the standard objective with a differentiable coherence term that regularizes adjacent plans and provides a coherence-aware initialization. Finally, we fine-tune the expert with reinforcement against a simulator-verifiable reward defined over a plan and its predecessor, optimizing for the sequential execution coherence that imitation alone cannot supply.

\subsection{VLA-Conditioned Diffusion Action Expert}
\label{subsec:vla_diffusion_expert}

\textbf{VLA representation (Stage~1).}
Each observation $O_k$ is encoded into a conditioning context $c_k$ for the planner. A visual backbone extracts geometric and appearance features from the multi-view images, while a driving-adapted vision-language model, fine-tuned once in Stage~1 and frozen afterwards, contributes scene-level semantic priors through its hidden states. Together with an embedding of the ego status $S_k$, these features are organized into the scene and ego tokens that constitute $c_k$ and condition the diffusion action expert.

\textbf{Diffusion action expert (Stage~2).}
Conditioned on the context $c_k$, an autoregressive module first emits a set of trajectory anchors, which a Diffusion Transformer (DiT) then refines. Rather than synthesizing a trajectory from scratch, the DiT models the residual between each anchor and the expert trajectory \citep{liao2025diffusiondrive}. It is optimized by the $\epsilon$-prediction objective
\begin{equation}
\mathcal{L}_{\mathrm{diff}}=\mathbb{E}_{i,\epsilon}\big\|\epsilon_\theta(x_i, i, c_k)-\epsilon\big\|_2^2,
\end{equation}
alongside a winner-takes-all regression $\mathcal{L}_{\mathrm{reg}}$ that draws the closest anchor toward the expert trajectory and a scoring loss $\mathcal{L}_{\mathrm{sc}}$ that trains the candidate ranker, forming the imitation objective
\begin{equation}
\mathcal{L}_{\mathrm{IL}}=\mathcal{L}_{\mathrm{diff}}+\lambda_{\mathrm{reg}}\,\mathcal{L}_{\mathrm{reg}}+\lambda_{\mathrm{sc}}\,\mathcal{L}_{\mathrm{sc}}.
\end{equation}
At inference the module produces $M$ candidates and deploys the one the scorer ranks highest. Imitation alone leaves the coherence between successive plans unconstrained, the gap that the coherence term introduced next begins to close.

\subsection{Reference-Based Transition COHERENCE}

\textbf{Coherence measure.}
To quantify how a plan revises the one before it, the current plan \(Y_k\) is compared against a reference \(Y_{k-1}\). During imitation the reference is the expert plan of the preceding log frame, cached offline and expressed in the current ego frame; during reinforcement it is the frozen Stage-2 trajectory deployed one step earlier rather than a plan from the model being updated. At evaluation both plans are drawn from the same deployed checkpoint in independent forward passes. Both plans are rolled out by the simulator into absolute-coordinate ego states, which removes the mismatch between their ego-centric frames, and are aligned by the offset \(s\) so that the comparison is restricted to their shared segment \(Y_{k-1}^{\mathrm{ov}}, Y_k^{\mathrm{ov}}\). On this segment, four dynamic features
\begin{equation}
\phi=\{a,\ j,\ \dot\psi,\ \ddot\psi\},
\end{equation}
the acceleration magnitude, jerk, yaw rate, and yaw acceleration, are compared through the root-mean-square deviation of each across the overlap $\mathcal{T}_{\mathrm{ov}}$,
\begin{equation}
d_q(Y_{k-1}, Y_k)=\sqrt{\frac{1}{|\mathcal{T}_{\mathrm{ov}}|}\sum_{t\in\mathcal{T}_{\mathrm{ov}}}\big(q_t(Y_k)-q_t(Y_{k-1})\big)^2}, \qquad q\in\phi.
\end{equation}
Two plans are deemed consistent when all four deviations stay within tolerance, giving the binary indicator
\begin{equation}\label{eq:ec}
\mathrm{EC}(Y_{k-1},Y_k)=\prod_{q\in\phi}\mathbb{1}\!\left[d_q(Y_{k-1},Y_k)\le\theta_q\right],
\end{equation}

with per-feature tolerances $\theta_q$. This indicator is exactly the extended-comfort quantity the simulator scores, making the signal simulator-verifiable rather than a hand-designed proxy.

\textbf{Coherence as a training signal.}
Because the indicator is non-differentiable, it enters training in two complementary forms. During imitation (Stage~2) it is relaxed into a smooth hinge that penalizes only violations,
\begin{equation}
\mathcal{L}_{\mathrm{tc}}=\frac{1}{|\phi|}\sum_{q\in\phi}\mathrm{SmoothL1}\!\left(\max\Big(0,\ \tfrac{d_q}{\theta_q}-1\Big)\right),
\end{equation}
which augments the imitation objective,
$\mathcal{L}_{\mathrm{Stage2}}=\mathcal{L}_{\mathrm{IL}}+\lambda_{\mathrm{tc}}\,\mathcal{L}_{\mathrm{tc}}$,
yielding a coherence-aware initialization without invoking the simulator. During reinforcement (Stage~3), where a differentiable surrogate is no longer needed, the exact indicator is optimized directly as the transition reward $r_{\mathrm{trans}}=\mathrm{EC}\in\{0,1\}$, developed in the reinforcement objective below.

\subsection{Diffusion-Policy Reinforcement with Consecutive-Plan Credit Assignment}

\textbf{Composite reward.}
For each observation, a group of $K$ trajectories is drawn from the current policy. For draw $g$, the scorer selects the deployed trajectory $Y_k^{(g)}$, whose simulator sub-scores are aggregated into a scalar reward that couples a multiplicative safety gate with a weighted average of progress, time-to-collision, single-frame comfort, and the transition term,
\begin{equation}
r_g=m_g\cdot\frac{5\,\mathrm{EP}_g+5\,\mathrm{TTC}_g+2\,\mathrm{C}_g+2\,\mathrm{EC}_g}{5+5+2+2}, \qquad m_g=\mathrm{NC}_g\cdot\mathrm{DAC}_g,
\end{equation}
where $\mathrm{EC}_g=\mathrm{EC}(Y_{k-1},Y_k^{(g)})$ is scored against the frozen reference. When no predecessor is available, the transition term is dropped and its weight removed from the denominator, rather than scored as zero.

\textbf{Advantage and credit assignment.}
A group-relative advantage $A_g=r_g-\bar r$, at a fixed scale, drives the update. Since the transition reward couples the current plan to its predecessor, an inconsistency implicates two plans at once, and penalizing both would drive the policy toward a trivially self-consistent, sluggish mode. ReTranDrive resolves this asymmetrically. The reference enters as a stop-gradient quantity \(\mathrm{sg}[Y_{k-1}]\) that is used only to compute the reward, so the advantage acts solely on the current draw,
\begin{equation}
A_g<0 \ \Longrightarrow\ \text{decrease}\ \log\pi_\theta\big(Y_k^{(g)}\mid O_k\big).
\end{equation}
An inconsistency is thereby charged entirely to the decision that produced it, never to the reference. During reinforcement the reference is the frozen Stage-2 plan, a cached constant with no gradient path to the policy, so the assignment is one-sided without explicit masking. When the reference is instead drawn from the policy itself (Table~\ref{tab:credit-assignment}), the same assignment is enforced by a stop-gradient on the predecessor; without it, the update would also lower the likelihood of the previous plan's forward pass and pull the two decisions toward each other.

\textbf{Optimization objective.}
Through the chain factorization of the diffusion likelihood, the group-relative signal is distributed over the denoising steps of each draw,
\begin{equation}
\mathcal{L}_{\mathrm{GRPO}}=-\frac{1}{KN}\sum_{g=1}^{K}\sum_{i=1}^{N} w_i\,A_g\,\log\pi_\theta\big(x_{i-1}^{(g)}\mid x_i^{(g)}, c_k\big),
\end{equation}
where $w_i$ follows a geometric schedule with ratio $\gamma$ that down-weights the early, high-variance denoising steps. To keep exploration near the imitation policy, trajectories $\tilde x$ sampled from the frozen Stage~2 decoder $\pi_{\bar\theta}$ are anchored by a behavior-cloning term
\begin{equation}
\mathcal{L}_{\mathrm{BC}}=-\mathbb{E}_{\tilde x\sim\pi_{\bar\theta}}\big[\log\pi_\theta(\tilde x\mid c_k)\big],
\end{equation}
giving the Stage~3 objective $\mathcal{L}_{\mathrm{Stage3}}=\mathcal{L}_{\mathrm{GRPO}}+\lambda_{\mathrm{BC}}\,\mathcal{L}_{\mathrm{BC}}$. Since each group is resampled from the current policy and a single gradient step is taken per batch, the behavior policy coincides with the target, so no importance-ratio correction or clipping is required.

\section{EXPERIMENTS}
\subsection{Experimental Setup}
\textbf{Datasets.}
We evaluate ReTranDrive on NAVSIM \citep{dauner2024navsim}, a data-driven benchmark for vision-based autonomous driving that pairs real-world driving logs with a non-reactive simulation protocol for scalable evaluation. It provides navtrain for training and navtest for evaluation. We report the v1 score (PDMS) and the extended score (EPDMS), which augments the v1 metrics with driving-direction and traffic-light compliance, lane keeping, history comfort, and extended comfort.

\textbf{Implementation Details.} We train ReTranDrive on 16 NVIDIA A800 GPUs through a three-stage pipeline. Stage~1 fine-tunes a released driving-oriented VLM \citep{xiong2026recogdrive} on our driving data for 5 epochs; the resulting VLM is then frozen, and only its cached hidden states are used downstream. Stage~2 trains the diffusion action expert and the scorer for 40 epochs, adapting the visual backbone with LoRA while keeping its base and the VLM frozen. Stage~3 fine-tunes the diffusion decoder and the scorer by diffusion-policy reinforcement for 4 epochs, holding the VLM and a frozen copy of the Stage-2 decoder fixed. All stages use AdamW with a per-GPU batch size of $8$ and a base learning rate of $2{\times}10^{-5}$ in Stage~1, $2{\times}10^{-4}$ in Stage~2, and $2{\times}10^{-5}$ in Stage~3, with cosine decay after $10\%$ linear warmup. The imitation objective uses $\lambda_{\mathrm{reg}}{=}1$ and $\lambda_{\mathrm{sc}}{=}1$, with coherence weight $\lambda_{\mathrm{tc}}{=}0.01$; Stage~3 samples $K{=}8$ trajectories per observation, discounts denoising steps by $\gamma{=}0.6$, and sets $\lambda_{\mathrm{BC}}{=}0.1$. Inference uses a 12-step DDIM process with $M{=}64$ candidates. Unless stated otherwise, PDMS and its sub-scores follow the v1 scorer, while EC and EPDMS are computed with the extended scorer; EP is reported under the matching scorer of each table, so the same checkpoint can show slightly different EP and TTC values between Tables 1 and 3 (v1) and Tables 4--6 (extended).

\subsection{Main Results}
As shown in Table~\ref{tab:navsim_comparison}, ReTranDrive attains a PDMS of 94.4, exceeding the best prior end-to-end (93.8) and VLA-based (92.4) planners and reaching 99.58\% of human driving performance (94.8). Table~\ref{tab:epdms_comparison} reports extended metrics, where ReTranDrive achieves a state-of-the-art EPDMS of 90.9. Compared with the strongest prior VLA method, CoWorld-VLA, and the strongest world-model method, Latent-WAM, it improves EPDMS by 0.9 and 1.6, respectively, while attaining the highest ego progress (93.4) and perfect traffic-light compliance (100.0). 

Among the extended metrics, EC is lower than that of most prior methods. This metric measures the sequential coherence between consecutive plans. Methods reporting higher EC simultaneously exhibit lower ego progress (86.0 to 88.9 versus 93.4), suggesting that a lower EC partly reflects more frequent plan revisions rather than degraded execution. The controlled comparison within the same planner isolates the effect of the objective, where the transition reward raises EC from 65.13 to 69.80 while preserving ego progress (Table~\ref{tab:transition-reward}). The same effect appears at a higher EC level: on DiffusionDrive, EC rises from 91.0 to 92.6 and EPDMS from 85.5 to 85.8 under the transition reward (Table~\ref{tab:lighter-planner}).

\begin{table}[tb]
\centering
\caption{Performance comparison on the NAVSIM navtest benchmark. Best results are highlighted in bold.}
\label{tab:navsim_comparison}
\fontsize{7}{8.2}\selectfont
\setlength{\tabcolsep}{7pt}
\begin{tabular}{l c c c c c c c}
\toprule
\textbf{Method} & \textbf{Venue} & \textbf{PDMS}$\uparrow$ & \textbf{NC}$\uparrow$ & \textbf{DAC}$\uparrow$ & \textbf{EP}$\uparrow$ & \textbf{TTC}$\uparrow$ & \textbf{Comf.}$\uparrow$ \\
\midrule
Human & -- & 94.8 & 100.0 & 100.0 & 87.5 & 100.0 & 99.9 \\
\midrule
\multicolumn{8}{l}{\textbf{End-to-End Methods}} \\
UniAD~\cite{hu2023planning}                  & CVPR'23    & 83.4 & 97.8 & 91.9 & 78.8 & 92.9 & \textbf{100} \\
iPad~\cite{guo2025ipad}                      & RA-L'26   & 91.7 & 98.6 & 98.3 & 88.0 & 94.9 & \textbf{100} \\
DiffusionDrive~\cite{liao2025diffusiondrive} & CVPR'25    & 88.1 & 98.2 & 96.2 & 82.2 & 94.7 & \textbf{100} \\
Centaur~\cite{sima2025centaur}               & arXiv'25   & 92.6 & \textbf{99.5} & 98.9 & 85.9 & \textbf{98.0} & \textbf{100} \\
DriveSuprim~\cite{yao2026drivesuprim}        & AAAI'26    & 93.5 & 98.6 & 98.6 & 91.3 & 95.5 & \textbf{100} \\
RAP-DINO~\cite{feng2025rap}                  & ICLR'26    & 93.8 & 99.1 & 98.9 & 90.3 & 96.7 & \textbf{100} \\
DrivoR~\cite{kirby2026drivor}                & CVPR'26    & 93.7 & 99.0 & 98.9 & 90.0 & 96.7 & \textbf{100} \\
\midrule
\multicolumn{8}{l}{\textbf{World Model Methods}} \\
LAW~\cite{li2024law}                         & ICLR'25    & 84.6 & 96.4 & 95.4 & 81.7 & 88.7 & 99.9 \\
FSDrive~\cite{zeng2025fsdrive}               & NeurIPS'25 & 85.1 & 98.2 & 93.8 & 80.1 & 93.3 & 99.9 \\
Epona~\cite{zhang2025epona}                  & ICCV'25    & 86.2 & 97.9 & 95.1 & 80.4 & 93.8 & 99.9 \\
PWM~\cite{zhao2025pwm}                       & NeurIPS'25 & 88.1 & 98.6 & 95.9 & 81.8 & 95.4 & \textbf{100} \\
WoTE~\cite{li2025wote}                       & ICCV'25    & 88.3 & 98.5 & 96.8 & 81.9 & 94.9 & 99.9 \\
ResWorld~\cite{zhang2026resworld}            & arXiv'26    & 89.0 & 98.9 & 96.5 & 83.1 & 95.6 & \textbf{100} \\
DriveLaW~\cite{xia2026drivelaw}              & CVPR'26    & 89.1 & 99.0 & 97.1 & 81.3 & 96.7 & \textbf{100} \\
\midrule
\multicolumn{8}{l}{\textbf{Vision-Language Model Methods}} \\
UniVLA~\cite{wang2025univla}                 & ICLR'26     & 81.7 & 96.9 & 91.1 & 76.8 & 91.7 & 96.7 \\
DriveVLA-W0~\cite{li2026drivevlaw0}          & ICLR'26    & 90.2 & 98.7 & \textbf{99.1} & 83.3 & 95.3 & 99.9 \\
ReCogDrive~\cite{xiong2026recogdrive}        & ICLR'26    & 90.8 & 97.9 & 97.3 & 87.3 & 94.9 & \textbf{100.0} \\
SGDrive~\cite{li2026sgdrive}                 & arXiv'26    & 91.1 & 98.6 & 97.8 & 85.8 & 96.2 & \textbf{100.0} \\
SpanVLA~\cite{zhou2026spanvla}               & arXiv'26   & 90.3 & 99.1 & 97.1 & 86.3 & 95.2 & \textbf{100.0} \\
LatentVLA~\cite{xie2026latentvla}            & arXiv'26   & 92.4 & 98.9 & 98.2 & 88.2 & 96.0 & \textbf{100.0} \\
\rowcolor{gray!25}
\textbf{ReTranDrive (ours)}                  & --         & \textbf{94.4} & 99.1 & 99.0 & \textbf{91.9} & 96.4 & \textbf{100.0} \\
\bottomrule
\end{tabular}
\end{table}

\begin{table}[tb]
\centering
\caption{Performance comparison on the NAVSIM navtest benchmark under the extended metrics.}
\label{tab:epdms_comparison}
\resizebox{0.92\textwidth}{!}{
\begin{tabular}{l c c c c c c c c c c c}
\toprule
\textbf{Method} & \textbf{Venue} & \textbf{NC}$\uparrow$ & \textbf{DAC}$\uparrow$ & \textbf{DDC}$\uparrow$ & \textbf{TL}$\uparrow$ & \textbf{EP}$\uparrow$ & \textbf{TTC}$\uparrow$ & \textbf{LK}$\uparrow$ & \textbf{HC}$\uparrow$ & \textbf{EC}$\uparrow$ & \textbf{EPDMS}$\uparrow$ \\
\midrule

\multicolumn{12}{l}{\textbf{End-to-End Methods}} \\
DiffusionDrive~\cite{liao2025diffusiondrive}   & CVPR'25  & 98.2 & 95.9 & 99.4 & 99.8 & 87.5 & 97.3 & 96.8 & 98.3 & 87.7 & 84.5 \\
DiffusionDriveV2~\cite{zou2025diffusiondrivev2} & arXiv'25 & 97.7 & 96.6 & 99.2 & 99.8 & 88.9 & 97.2 & 96.0 & 97.8 & 91.0   & 87.5 \\
\midrule

\multicolumn{12}{l}{\textbf{World Model Methods}} \\
WoTE~\cite{li2025wote}                         & ICCV'25  & 98.5 & 96.8 & 98.8 & 99.8 & 86.1 & 97.9 & 95.5 & 98.3 & 82.9 & 87.7 \\
DreamerAD~\cite{yang2026dreamerad}             & arXiv'26 & 98.0 & 97.2 & 99.5 & 99.8 & 87.8 & 97.4 & 97.5 & 98.3 & 72.4 & 87.7 \\
PWM~\cite{zhao2025pwm}                         & NeurIPS'25 & 98.8 & 95.9 & 99.4 & 99.9 & 86.4 & 98.4 & 97.6 & 98.3 & 85.3 & 88.2 \\
DriveLaW~\cite{xia2026drivelaw}                & CVPR'26  & 98.7 & 96.9 & \textbf{99.6} & 99.8 & 87.5 & 98.3 & 97.6 & \textbf{98.4} & 77.4 & 88.6 \\
Latent-WAM~\cite{wang2026latentwam}            & arXiv'26 & 98.1 & 97.3 & \textbf{99.6} & 99.8 & 87.7 & 97.3 & 97.6 & 98.1 & \textbf{87.3} & 89.3 \\
\midrule

\multicolumn{12}{l}{\textbf{Vision-Language Model Methods}} \\
DriveVLA-W0~\cite{li2026drivevlaw0}            & ICLR'26  & 98.5 & \textbf{99.1} & 98.0 & 99.7 & 86.4 & 98.1 & 93.2 & 97.9 & 58.9 & 86.1 \\
SGDrive~\cite{li2026sgdrive}                   & arXiv'26  & 98.6 & 94.3 & 99.5 & 99.9 & 86.0 & 97.9 & 96.1 & 98.3 & 85.9 & 86.2 \\
DriveWorld-VLA~\cite{liu2026driveworldvla}     & arXiv'26 & 98.6 & \textbf{99.1} & \textbf{99.6} & 99.8 & 87.4 & 97.9 & 97.0 & 97.8 & 78.6 & 86.8 \\
CoWorld-VLA~\cite{huang2026coworldvla}         & arXiv'26 & \textbf{99.1} & 97.0 & \textbf{99.6} & 99.9 & 87.8 & 98.5 & \textbf{97.7} & 98.2 & 86.2 & 90.0 \\
\rowcolor{gray!25}
\textbf{ReTranDrive (ours)}                    & --        & 99.0 & 98.9 & 99.0 & \textbf{100.0} & \textbf{93.4} & \textbf{98.7} & 95.8 & 97.1 & 69.8 & \textbf{90.9} \\
\bottomrule
\end{tabular}
}
\end{table}

\begin{figure}[tb]
  \centering
  \includegraphics[width=0.92\linewidth]{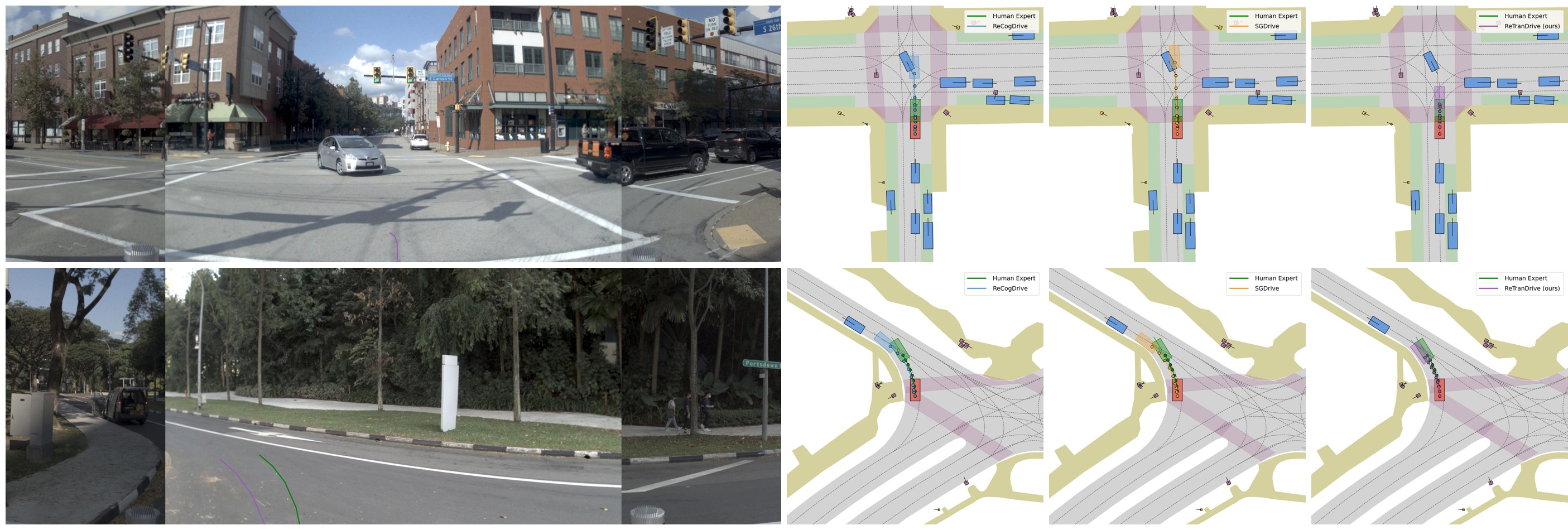}\\[2pt]
  \begin{tabular}{>{\centering\arraybackslash}p{0.44\linewidth}
                  >{\centering\arraybackslash}p{0.1\linewidth}
                  >{\centering\arraybackslash}p{0.15\linewidth}
                  >{\centering\arraybackslash}p{0.14\linewidth}}
    \small Front Concat View & \small ReCogDrive & \small SGDrive & \small ReTranDrive \\
  \end{tabular}
  \caption{Qualitative comparison with prior methods on representative NAVSIM scenarios. Ground-truth trajectories are in green; ReCogDrive, SGDrive, and ReTranDrive predictions are in light blue, orange, and purple, respectively.}
  \label{fig:qualitative-comparison}
\end{figure}

Figure~\ref{fig:qualitative-comparison} compares ReTranDrive with ReCogDrive and SGDrive on two interactive scenarios. In the intersection case (top row), the ReCogDrive and SGDrive predictions extend into the path of the vehicle crossing the junction, whereas ReTranDrive yields and stops short of it. In the left-turn case (bottom row), both baselines drift left and approach the rear of the oncoming vehicle, while ReTranDrive follows the expert path and stays within its own lane.

\subsection{Ablation}
As shown in Table~\ref{tab:ablation-components}, each component contributes to the final performance. The base model (ID 0) reaches a PDMS of 84.42, an EPDMS of 84.71, and an EC of 58.66. Adding the VLA representation (ID 1) raises PDMS to 90.92 (+6.50), EPDMS to 87.89 (+3.18), and EC to 60.21 (+1.55). Adding the diffusion action expert (ID 2a) further improves PDMS to 94.06 (+3.14), EPDMS to 90.10 (+2.21), and EC to 62.15 (+1.94). Adding the imitation-stage coherence term alone (ID 2b) further improves PDMS to 94.17 (+0.11), EPDMS to 90.35 (+0.25), and EC to 65.10 (+2.95), providing a coherence-aware initialization. Adding diffusion-policy reinforcement with the transition reward (ID 3) further improves EPDMS to 90.94 (+0.59), PDMS to 94.40 (+0.23), and EC to 69.80 (+4.70), with ego progress rising from 90.76 to 91.93, showing that the transition objective improves sequential behavior without suppressing progress.

\begin{table}[tb]
\centering
\caption{Ablation study on the proposed components of ReTranDrive.}
\label{tab:ablation-components}
\small
\setlength{\tabcolsep}{1.5pt}
\resizebox{\textwidth}{!}{
\begin{tabular}{c cccc cccccccc}
\toprule
\multirow{2}{*}{ID} & \multirow{2}{*}{\makecell{VLA\\representation}} & \multirow{2}{*}{\makecell{Diffusion\\action expert}} & \multirow{2}{*}{\makecell{Coherence term\\\(L_{tc}\)}} & \multirow{2}{*}{\makecell{Diffusion-policy\\reinforcement}} & \multicolumn{8}{c}{Metrics} \\
\cmidrule(lr){6-13}
 & & & & & NC\(\uparrow\) & DAC\(\uparrow\) & EP\(\uparrow\) & TTC\(\uparrow\) & Comf.\(\uparrow\) & EC\(\uparrow\) & \cellcolor{gray!25}PDMS & \cellcolor{gray!25}EPDMS \\
\midrule
0 (Base) & \(\times\) & \(\times\) & \(\times\) & \(\times\) & 98.11 & 93.22 & 78.48 & 93.78 & 99.99 & 58.66 & 84.42 & 84.71 \\
1 (Stage 1) & \checkmark & \(\times\) & \(\times\) & \(\times\) & 98.63 & 97.65 & 85.59 & 96.27 & 100.00 & 60.21 & 90.92 & 87.89 \\
2a & \checkmark & \checkmark & \(\times\) & \(\times\) & 99.32 & 99.28 & 89.37 & 97.65 & 100.00 & 62.15 & 94.06 & 90.10 \\
2b (Stage 2) & \checkmark & \checkmark & \checkmark & \(\times\) & 99.23 & 99.07 & 90.76 & 96.85 & 100.00 & 65.10 & 94.17 & 90.35 \\
3 (Stage 3) & \checkmark & \checkmark & \checkmark & \checkmark & 99.05 & 98.95 & 91.93 & 96.44 & 100.00 & 69.80 & \cellcolor{gray!25}\textbf{94.40} & \cellcolor{gray!25}\textbf{90.94} \\
\bottomrule
\end{tabular}
}
\end{table}

\begin{figure}[tb]
  \centering
  \includegraphics[width=0.92\linewidth]{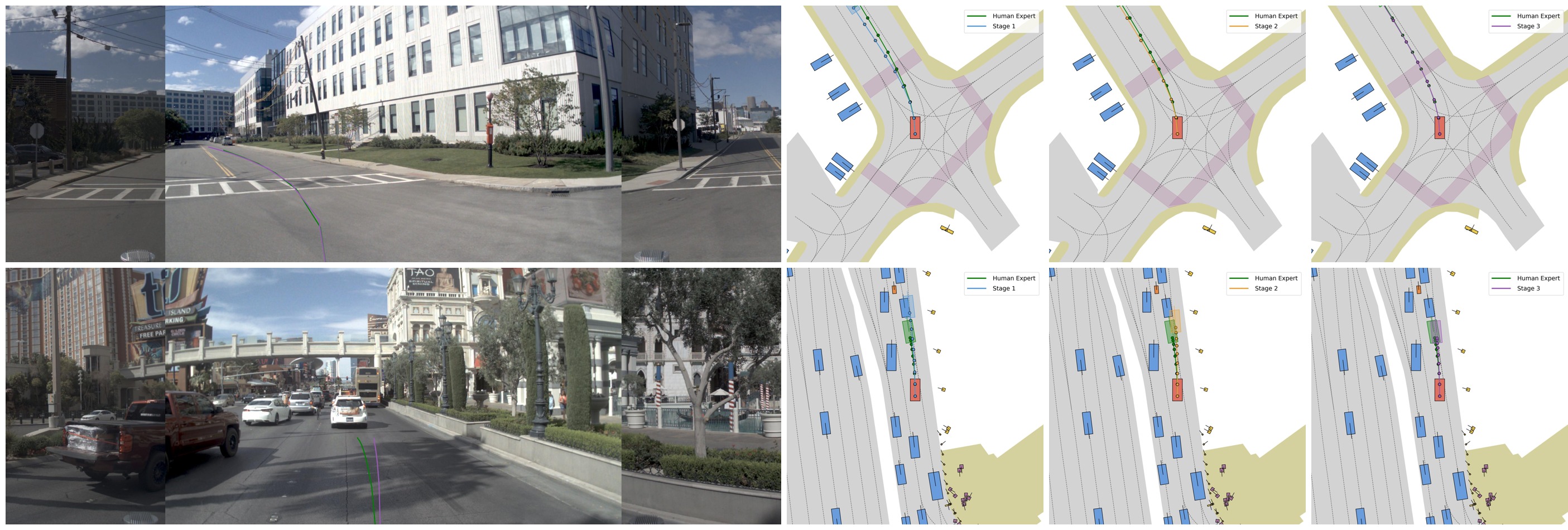}\\[2pt]
  \begin{tabular}{>{\centering\arraybackslash}p{0.46\linewidth}
                  >{\centering\arraybackslash}p{0.15\linewidth}
                  >{\centering\arraybackslash}p{0.1\linewidth}
                  >{\centering\arraybackslash}p{0.14\linewidth}}
    \small Front Concat View & \small Stage 1 & \small Stage 2 & \small Stage 3 \\
  \end{tabular}
  \caption{Qualitative comparison across the three training stages on representative NAVSIM scenarios. Ground-truth trajectories are in green; Stage 1, Stage 2, and Stage 3 predictions are in blue, orange, and purple, respectively.}
  \label{fig:ablation_qualitative-comparison}
\end{figure}

Figure~\ref{fig:ablation_qualitative-comparison} illustrates the effect of the three training stages on two representative scenarios. In the intersection case (top row), the Stage-1 prediction drifts beyond the lane boundary and departs from the expert path, whereas Stage 3 tracks the expert throughout the maneuver, with Stage 2 in between. In the multi-lane case (bottom row), the Stage-1 and Stage-2 predictions reach into the lead vehicle, a rear-end conflict that imitation alone does not resolve; Stage 3 instead holds behind the lead vehicle in this case, resolving the conflict while staying closest to the expert. 

Table~\ref{tab:transition-reward} compares the transition reward with two alternatives. A per-frame reward yields an EC of 65.13 and an EPDMS of 90.45, while replacing the binary indicator with a continuous SmoothL1 penalty on $d_q$ raises both to 66.73 and 90.63 but still trails the binary form, which attains the best EC (69.80) and EPDMS (90.94), with ego progress essentially unchanged across the three variants. 

\begin{table}[tb]
  \centering
  
  \begin{minipage}[t]{0.49\linewidth}
    \centering
    \caption{Comparison of transition reward forms.}
    \label{tab:transition-reward}
    \fontsize{8.9}{9.6}\selectfont
    \setlength{\tabcolsep}{3pt}
    \begin{tabular}{lccc}
    \toprule
    Transition reward & EC & EP & \cellcolor{gray!25}EPDMS \\
    \midrule
    None (per-frame) & 65.13 & 93.39 & 90.45 \\
    Continuous & 66.73 & 93.57 & 90.63 \\
    Binary EC (ours) & 69.80 & 93.40 & \cellcolor{gray!25}90.94 \\
    \bottomrule
    \end{tabular}
  \end{minipage}
  \hfill
  \begin{minipage}[t]{0.49\linewidth}
    \centering
    \caption{Ablation on credit assignment.}
    \label{tab:credit-assignment}
    \fontsize{8}{9}\selectfont 
    \setlength{\tabcolsep}{1.5pt} 
    \begin{tabular}{cccccccc}
    \toprule
    ID & \makecell{Frozen\\reference} & \makecell{Stop-\\gradient} & \(\bar{d}_{\text{ref}}\) & \(\text{EC}_{\text{ref}}\) & EC & EP & \cellcolor{gray!25}EPDMS \\
    \midrule
    1 & \checkmark & \checkmark & 0.2522 & 65.47 & 69.80 & 93.40 & \cellcolor{gray!25}90.94 \\
    2 & \(\times\) & \checkmark & 0.2676 & 64.52 & 68.98 & 93.51 & 90.78 \\
    3 & \(\times\) & \(\times\) & 0.2752 & 66.36 & 72.12 & 92.27 & 90.71 \\
    \bottomrule
    \end{tabular}
  \end{minipage}
\end{table}

\begin{figure}[tb]
  \centering
  \includegraphics[width=0.92\linewidth]{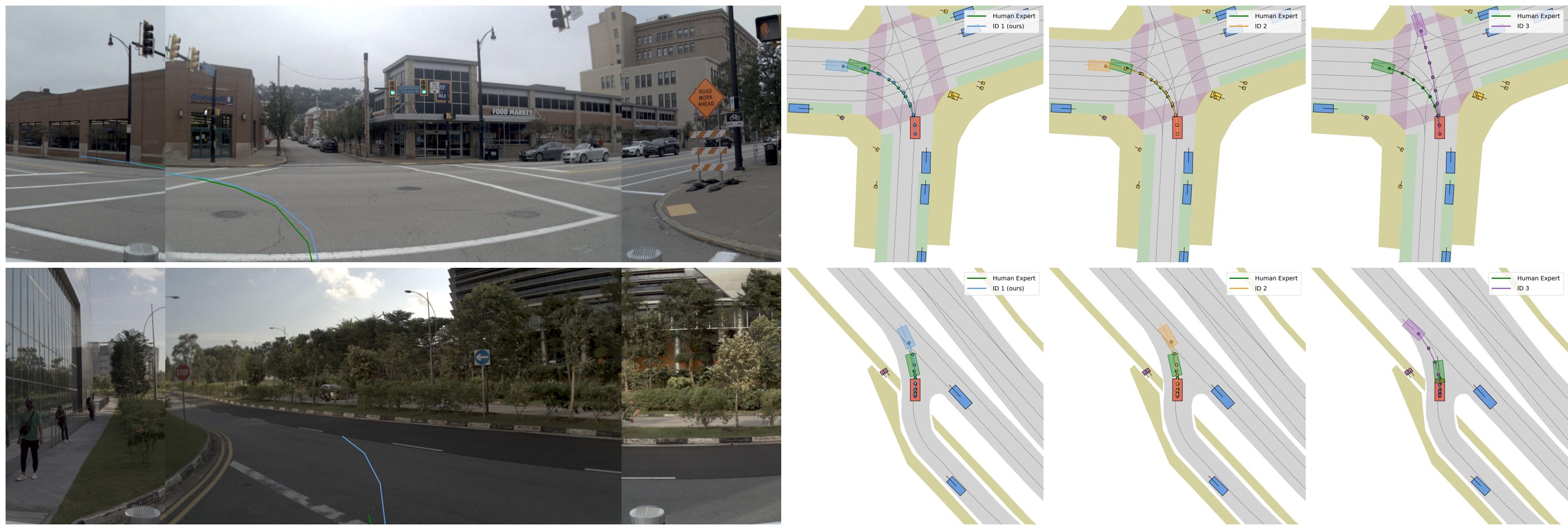}\\[2pt]
  \begin{tabular}{>{\centering\arraybackslash}p{0.46\linewidth}
                  >{\centering\arraybackslash}p{0.15\linewidth}
                  >{\centering\arraybackslash}p{0.1\linewidth}
                  >{\centering\arraybackslash}p{0.14\linewidth}}
    \small Front Concat View & \small ID 1 & \small ID 2 & \small ID 3 \\
  \end{tabular}
  \caption{Qualitative comparison of the credit-assignment variants of Table~\ref{tab:credit-assignment} on representative NAVSIM scenarios. Ground-truth trajectories are in green; ID 1 (ours), ID 2, and ID 3 predictions are in blue, orange, and purple, respectively.}
  \label{fig:qualitative-comparison-prior}
\end{figure}

Table~\ref{tab:credit-assignment} isolates the credit-assignment design. Using the fixed Stage-2 plan as the reference together with a stop-gradient (ID 1) attains an EC of 69.80 and the best EPDMS of 90.94, with ego progress at 93.40. Replacing the reference with the model's own previous plan while keeping the stop-gradient (ID 2) lowers EC to 68.98 and EPDMS to 90.78, with the deviation from the frozen reference (\(d_{ref}\)) staying bounded (0.2522, 0.2676, and 0.2752 for IDs 1 to 3, measured at the start of Stage 3). Tracking this deviation at each Stage-3 epoch shows that it increases by at most 15\% over the four epochs (0.2522 to 0.2784 for ID 1, 0.2676 to 0.2858 for ID 2, and 0.2752 to 0.3162 for ID 3) and stays below 0.32. Removing the stop-gradient (ID 3) charges inconsistency to both plans, raising EC to 72.12 but dropping progress (92.27) and EPDMS (90.71) due to a sluggish, overly self-consistent mode. Across the three variants, (\(EC_{ref}\)), computed against the frozen Stage-2 plan for all rows, orders them in the same way as EC (64.52/68.98, 65.47/69.80, and 66.36/72.12), showing that coherence against the frozen reference carries over to the policy's own consecutive plans, while the stop-gradient keeps this coherence from collapsing into the low-progress mode of ID 3.

Figure~\ref{fig:qualitative-comparison-prior} visualizes the credit-assignment variants of Table~\ref{tab:credit-assignment} on two left-turn scenarios. In the intersection case (top row), ID 1 and ID 2 both follow the expert's left turn, with ID 2 extending slightly further and bending differently, while ID 3 barely turns and drives straight across the intersection, separating entirely from the expert path. The curved-road case (bottom row) exhibits the same ordering, with the endpoint overrun growing from ID 1 to ID 3 and ID 3 drifting toward the oncoming lane. 

Table~\ref{tab:transition-subsets} further breaks down the comparison of Table~\ref{tab:transition-reward} by frame type. Frames are split into Stable and Revised subsets according to whether the log trajectory itself departs from the previous plan; the two subsets contain approximately 90\% and 10\% of the evaluation frames, respectively, and EC on Revised frames is expected to be low since these frames require a change. On Stable frames, the transition reward raises EC from 70.98 to 75.98 (+5.00) while EP stays essentially unchanged (93.24 to 93.23), indicating that unwarranted changes are suppressed rather than traded for progress. On Revised frames, EC moves from 12.05 to 13.64, so both variants still depart from the previous plan on roughly 87\% of these frames; EP rises from 96.10 to 96.28, NC remains at 98.90, and TTC improves from 98.49 to 98.59, confirming that necessary changes and safety are preserved.

\begin{table}[tb]
\centering
\caption{Effect of the transition reward on stable and revised frames.}
\label{tab:transition-subsets}
\small
\setlength{\tabcolsep}{1.5pt}
\begin{tabular}{l cc cccc}
\toprule
\multirow{2}{*}{Transition reward} & \multicolumn{2}{c}{Stable} & \multicolumn{4}{c}{Revised} \\
\cmidrule(lr){2-3} \cmidrule(lr){4-7}
 & EC & EP & EC & EP & NC & TTC \\
\midrule
None (per-frame) & 70.98 & 93.24 & 12.05 & 96.10 & 98.90 & 98.49 \\
Binary EC (ours) & \textbf{75.98} & 93.23 & 13.64 & \textbf{96.28} & 98.90 & \textbf{98.59} \\
\bottomrule
\end{tabular}
\end{table}

\subsection{Closed-loop hazard response}
\label{sec:hugsim}

To further examine whether the consistency objective preserves timely responses to sudden hazards, the per-frame and transition-reward checkpoints are evaluated in HUGSIM~\cite{zhou2025hugsim}. On the 204 Medium+Hard pairs in which the two checkpoints both encounter a hazard, the response rate changes from 66.2\% to 65.4\% (McNemar $p = 0.79$) and the median delay from 2.75\,s to 2.88\,s (paired increase 0.12\,s, 95\% CI upper bound 0.50\,s); the no-collision score and HDScore are unchanged, while comfort improves from 0.900 to 0.938 ($p < 0.001$; App.~\ref{app:hugsim}).

\section{CONCLUSION}
We introduced ReTranDrive, a reinforced transition-aware framework that shifts the planning objective from single-step planning quality to sequential execution coherence. Rather than scoring a trajectory from the current observation alone, ReTranDrive defines rewards over consecutive plan pairs, realized in a VLM-conditioned diffusion planner both as a differentiable coherence term during imitation and as a simulator-verifiable reward during reinforcement, with an inconsistency charged to the decision that produced it. On NAVSIM, ReTranDrive achieves state-of-the-art performance and near-human driving quality. Our closed-loop evaluation is limited to replayed scenes with injected actors; generative multi-agent traffic remains future work.

\subsection*{AI use statement}
Generative AI tools were used solely as writing assistants to improve the clarity, grammar, and readability of this manuscript. They were not used for research ideation, methodology design, experimental implementation, data analysis, or the interpretation of results. All AI-assisted text was reviewed and verified by the authors, who take responsibility for the final content.

\bibliography{iclr2027_conference}
\bibliographystyle{iclr2027_conference}

\newpage
\appendix
\section{Appendix}
\subsection{Stable and Revised Frames}
\label{app:stable-revised}

To differentiate frames where the plan should remain consistent with its predecessor from those where it should adapt, evaluation frames are partitioned according to whether the logged trajectory deviates from its preceding counterpart. Specifically, a frame is labeled Stable when \(\mathrm{EC}(Y^{\mathrm{log}}_{k-1}, Y^{\mathrm{log}}_{k}) = 1\) and Revised otherwise, obviating manual annotation or heuristic hazard definitions. Table~\ref{tab:subset-stats} summarizes the resulting statistics. The Stable subset comprises 9,044 frames (90.08\%) with a mean speed of 5.21 m/s and a mean EP of 93.24, whereas the Revised subset accounts for 996 frames (9.92\%) with a mean speed of 6.08 m/s and a mean EP of 96.10. Subset-specific comparisons are conducted within identical frame partitions, confining differences in difficulty to the absolute EC level rather than to frame composition. These statistics are restricted to the 10,040 frames possessing a valid predecessor, on which EC is defined, whereas the EP in Table~\ref{tab:transition-reward} is averaged over the full navtest split.

\begin{table}[t]
\centering
\caption{Frame-level statistics of the stable and revised subsets of navtest.}
\label{tab:subset-stats}
\small
\setlength{\tabcolsep}{1.5pt}
\begin{tabular}{l l c c c c}
\toprule
Subset & Criterion & \#Frames & Share (\%) & Mean speed (m/s) & Mean EP \\
\midrule
Stable & \(\mathrm{EC}(Y^{\mathrm{log}}_{k-1}, Y^{\mathrm{log}}_{k}) = 1\) & 9044 & 90.08 & 5.21 & 93.24 \\
Revised & \(\mathrm{EC}(Y^{\mathrm{log}}_{k-1}, Y^{\mathrm{log}}_{k}) = 0\) & 996 & 9.92 & 6.08 & 96.10 \\
All & --- & 10040 & 100.00 & 5.29 & 93.52 \\
\bottomrule
\end{tabular}
\end{table}

\begin{figure}[tb]
\centering
\includegraphics[width=\textwidth]{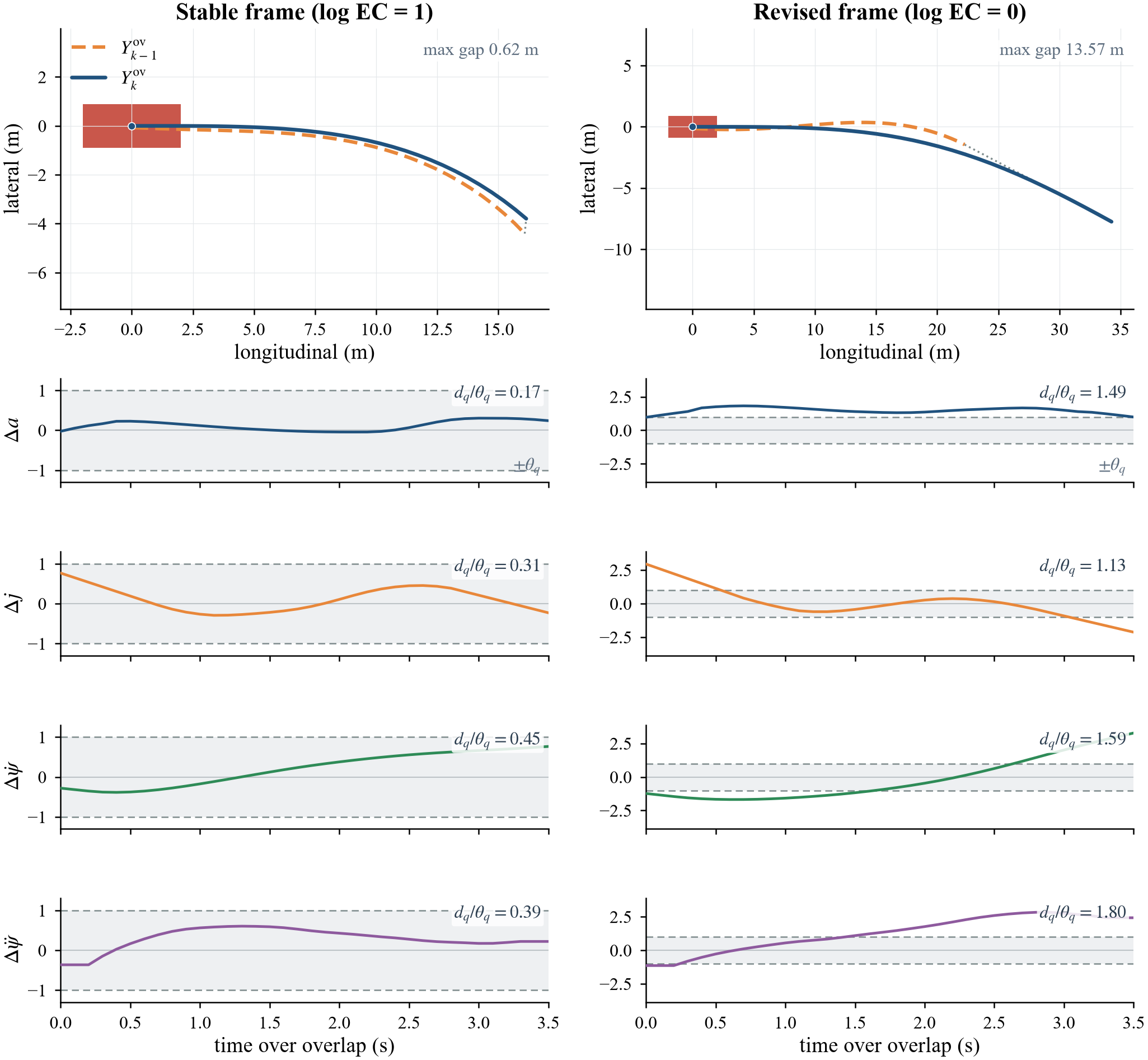}
\caption{Consecutive plans and their kinematic differences on a stable frame (left) and a revised frame (right). The orange dashed and blue solid curves denote \(Y^{\mathrm{ov}}_{k-1}\) and \(Y^{\mathrm{ov}}_{k}\), respectively.}
\label{fig:consecutive-plans}
\end{figure}

Figure~\ref{fig:consecutive-plans} illustrates what EC measures on individual frames, complementing the subset statistics in Table~\ref{tab:subset-stats}. The upper row plots \(Y_{k-1}^{\mathrm{ov}}\) and \(Y_{k}^{\mathrm{ov}}\) over their shared horizon; the four lower rows plot the per-step differences of acceleration, jerk, yaw rate, and yaw acceleration, each normalized by its tolerance \(\theta_q\), so that the shaded band \(\pm\theta_q\) marks the admissible range. The value in each panel is the RMS deviation \(d_q/\theta_q\) over the overlap, which enters the indicator in Eq.~\ref{eq:ec}. On the stable frame (left), the two plans nearly coincide with a maximum gap of 0.62 m, and the four ratios \(d_q/\theta_q\) are 0.17, 0.31, 0.45, and 0.39, all below one and hence inside the band, giving EC = 1. On the revised frame (right), the log trajectory itself departs from its predecessor and the ratios rise to 1.49, 1.13, 1.59, and 1.80, all above one; every channel leaves the band, giving EC = 0. The change appears in all four kinematic channels together rather than in a single noisy dimension, and the model departs in the same direction as the human, whose lateral offset grows from 0.9 m to 4.84 m.

\subsection{Credit Assignment with Unsafe Predecessors}
\label{app:unsafe-predecessor}

Restricting the analysis to the 154 frames whose predecessor plan is unsafe under both checkpoints, Table~\ref{tab:unsafe-predecessor} reports the outcome. With the per-frame reward, 35 unsafe predecessors are overturned and corrected safely, 27 are overturned but remain unsafe, 39 are honored and safe, and 53 are honored and remain unsafe. With the transition reward, safe corrections rise from 35 to 64 and carried-over errors fall from 53 to 38, while unsafe overturns fall from 27 to 20. The overturn rate increases from 40.3\% (62 of 154) to 54.5\% (84 of 154), and the accuracy of overturning, defined as the fraction of overturned frames that become safe, increases from 56.5\% to 76.2\%. EP increases from 94.27 to 94.57, ruling out over-correction that slows the vehicle. Because both rows are evaluated on the identical frame set, the counts are directly comparable. Compared to the per-frame reward, the transition reward surpasses it by 14.2 points in the overturn rate and by 19.7 points in safe-overturn accuracy, demonstrating that the consistency gain derives from correcting unsafe predecessors more accurately rather than from sacrificing safety for consistency.
\begin{table}[tb]
\centering
\caption{Outcome on the 154 frames whose predecessor plan is unsafe under both checkpoints. A frame is Overturned when \(\mathrm{EC}(Y_{k-1}, Y_k) = 0\) and Honored when \(\mathrm{EC}(Y_{k-1}, Y_k) = 1\); Safe denotes NC = 1 and DAC = 1 for the current plan. Both rows share the same frame set, so the comparison is paired; EP is the full-benchmark score of each checkpoint.}
\label{tab:unsafe-predecessor}
\small
\setlength{\tabcolsep}{4pt} 
\renewcommand{\arraystretch}{1.2} 
\begin{tabular}{l c c c c c c}
\toprule
Transition reward & \#Frames & \makecell{Overturned\\\& safe} & \makecell{Overturned\\\& unsafe} & \makecell{Honored\\\& safe} & \makecell{Honored\\\& unsafe} & EP \\
\midrule
None (per-frame) & 154 & 35 & 27 & 39 & 53 & 94.27 \\
Binary EC (ours) & 154 & 64 & 20 & 32 & 38 & 94.57 \\
\bottomrule
\end{tabular}
\end{table}

\subsection{Temporal-Consistency Baselines}
\label{app:baselines}

Baselines are categorized by whether they require training. Temporal ensembling and hysteresis operate at inference time on the checkpoint trained with the per-frame reward: the former blends overlapping segments as in ACT ~\cite{zhao2023learning} with weight \(\alpha\), whereas the latter retains the candidate closest to \(Y_{k-1}\) unless the top-scoring candidate leads by \(\delta\). For each heuristic the setting with the best EPDMS is reported, and the full sweep over \(\alpha\) and \(\delta\) is provided in Table~\ref{tab:baseline-hyperparams}. The history-conditioned baseline instead takes the previous plan as an additional input and is retrained, as indicated by the Trained column.

Table~\ref{tab:consistency-baselines} compares the resulting variants. Temporal ensembling raises EC on both subsets (70.98 to 75.30 on Stable and 12.05 to 15.86 on Revised). Such near-uniform smoothing does not discriminate between frames that warrant a plan update and those that do not, and is accompanied by a decrease in EPDMS to 89.10, with Revised NC and TTC falling to 98.64 and 96.49. Hysteresis lowers Stable EC to 66.59 and EPDMS to 89.87. The history-conditioned baseline leaves Stable EC (70.88 vs. 70.98) and EC (65.10 vs. 65.13) essentially unchanged and lowers EPDMS to 90.35, indicating that supplying the previous plan as an input is not equivalent to optimizing the transition as an objective. In contrast to the inference-time heuristics and the history-conditioned variant, the proposed transition reward is the only method that raises Stable EC substantially (70.98 to 75.98) while keeping Revised EC comparable to that of the per-frame reward (12.05 to 13.64); it attains the highest EPDMS (90.94) and EC (69.80), with EP unchanged at 93.40 and Revised TTC improved from 98.49 to 98.59.

\begin{table}[tb]
\centering
\caption{Comparison with temporal-consistency baselines under the same architecture.}
\label{tab:consistency-baselines}
\small
\setlength{\tabcolsep}{1.5pt}
\begin{tabular}{l c ccc c ccc}
\toprule
\multirow{2}{*}{Method} & \multirow{2}{*}{Trained} & \multirow{2}{*}{EPDMS} & \multirow{2}{*}{EC} & \multirow{2}{*}{EP} & \multicolumn{1}{c}{Stable} & \multicolumn{3}{c}{Revised} \\
\cmidrule(lr){6-6} \cmidrule(lr){7-9}
 & & & & & EC & EC & NC & TTC \\
\midrule
None (per-frame) & \(\times\) & 90.45 & 65.13 & 93.39 & 70.98 & 12.05 & 98.90 & 98.49 \\
Temporal ensembling & \(\times\) & 89.10 & 69.40 & 93.40 & 75.30 & 15.86 & 98.64 & 96.49 \\
Hysteresis & \(\times\) & 89.87 & 61.23 & 93.34 & 66.59 & 12.55 & 98.90 & 98.49 \\
History-conditioned & \checkmark & 90.35 & 65.10 & 92.57 & 70.88 & 12.65 & 99.20 & 98.80 \\
Binary EC (ours) & \checkmark & 90.94 & 69.80 & 93.40 & 75.98 & 13.64 & 98.90 & 98.59 \\
\bottomrule
\end{tabular}
\end{table}

Table~\ref{tab:baseline-hyperparams} reports the sweep over the two heuristic parameters. For temporal ensembling, increasing \(\alpha\) from 0.3 to 0.7 raises EC from 69.40 to 74.29, above the 69.80 of the proposed reward, but EPDMS falls monotonically from 89.10 to 87.10, EP from 93.40 to 92.85, and Revised NC from 98.64 to 98.54; the consistency is thus obtained by anchoring the plan to its predecessor at the cost of planning quality and safety. For hysteresis, EPDMS does not exceed 89.87 and EC ranges only between 58.15 and 61.23. The setting with the best EPDMS for each heuristic, \(\alpha = 0.3\) and \(\delta = 0.01\), is the one reported in Table~\ref{tab:consistency-baselines} and remains below the proposed reward on EPDMS.

\begin{table}[tb]
\centering
\caption{Hyperparameter sweep of the two inference-time heuristics. \(\alpha\) denotes the temporal-ensembling blend weight and \(\delta\) the hysteresis margin. }
\label{tab:baseline-hyperparams}
\small
\setlength{\tabcolsep}{1.5pt}
\begin{tabular}{l c c c c c}
\toprule
Heuristic & Setting & EPDMS & EC & EP & Revised NC \\
\midrule
\multirow{3}{*}{Temporal ensembling} & \(\alpha = 0.3\) & 89.10 & 69.40 & 93.40 & 98.64 \\
 & \(\alpha = 0.5\) & 88.74 & 72.37 & 93.33 & 98.59 \\
 & \(\alpha = 0.7\) & 87.10 & 74.29 & 92.85 & 98.54 \\
\cmidrule(lr){2-6}
\multirow{3}{*}{Hysteresis} & \(\delta = 0.01\) & 89.87 & 61.23 & 93.34 & 98.90 \\
 & \(\delta = 0.03\) & 89.22 & 58.84 & 93.05 & 99.00 \\
 & \(\delta = 0.05\) & 88.90 & 58.15 & 92.73 & 98.90 \\
\bottomrule
\end{tabular}
\end{table}
\subsection{Generality on a Lighter Planner}
\label{app:lighter-planner}

To evaluate whether the transition reward is specific to the VLM-conditioned planner, the reward is applied to DiffusionDrive~\cite{liao2025diffusiondrive}, which replaces the VLM context with a truncated diffusion policy over trajectory anchors and is trained following its released recipe. Table~\ref{tab:lighter-planner} summarizes the results. Diffusion-policy reinforcement alone improves PDMS from 88.1 to 91.2, EPDMS from 84.5 to 85.5, EC from 87.7 to 91.0, and EP from 87.5 to 88.9. Incorporating the transition reward on top further enhances all metrics, achieving 91.8 PDMS, 85.8 EPDMS, 92.6 EC, and 89.1 EP without any degradation. Compared to diffusion-policy reinforcement alone, the transition reward yields an additional gain of 0.6 PDMS and 1.6 EC, while lifting EPDMS and EP by 0.3 and 0.2, respectively. These results indicate that the proposed objective is not tied to the VLM context and improves sequential consistency on a planner without a VLM.

\begin{table}[tb]
\centering
\caption{Transition reward on a lighter planner.}
\label{tab:lighter-planner}
\small
\setlength{\tabcolsep}{1.5pt}
\begin{tabular}{l c c c c c c}
\toprule
Planner & Diffusion-policy reinforcement & Transition reward & PDMS & EPDMS & EC & EP \\
\midrule
\multirow{3}{*}{DiffusionDrive} & \(\times\) & \(\times\) & 88.1 & 84.5 & 87.7 & 87.5 \\
 & \checkmark & \(\times\) & 91.2 & 85.5 & 91.0 & 88.9 \\
 & \checkmark & \checkmark & 91.8 & 85.8 & 92.6 & 89.1 \\
\bottomrule
\end{tabular}
\end{table}

\subsection{Closed-loop hazard response}
\label{app:hugsim}

We evaluate the per-frame and transition-reward checkpoints in HUGSIM~\cite{zhou2025hugsim}, a closed-loop simulator built on reconstructed nuScenes, KITTI-360, Waymo and PandaSet scenes, in which the ego is driven by the evaluated planner and additional road users are injected as constant-velocity vehicles (Medium, Hard) or as an ego-predicting adversarial planner (Extreme). The two checkpoints run on the same scenario files, initial states and replays. Because an injected actor exists from the first frame, the hazard onset is the step at which it first appears within 20\,m of the logged ego reference path; for the constant-velocity tiers this onset does not depend on the policy, whereas in the ego-predicting tier it can differ between checkpoints and the tier is reported separately. A response is a departure of the plan from its rolling baseline that persists for two steps, and the delay is measured from onset to that step in seconds.

On the 204 Medium+Hard pairs, the response rate changes from 66.2\% to 65.4\% (McNemar $p = 0.79$) and the median delay from 2.75\,s to 2.88\,s, a paired difference of $+0.12$\,s whose 95\% confidence interval has an upper bound of 0.50\,s (Wilcoxon $p = 0.58$). Across tiers the differences are at most 1.2 percentage points in response rate and 0.12\,s in delay, and the no-collision score is unchanged (0.521 versus 0.517, $p = 0.78$). In the extreme tier, where injected actors react to the ego and onsets can differ between checkpoints, response rates are 50.5\% versus 49.4\% and delays 2.25\,s versus 2.25\,s ($p = 0.86$ and $0.92$). The increase is about 4\% of the median delay (0.12\,s on 2.88\,s), while riding comfort improves from 0.900 to 0.938 ($p < 0.001$) and HDScore and PDMS remain unchanged (Table~\ref{tab:hugsim-secondary}).

\begin{table}[t]
\centering
\caption{Closed-loop hazard response on HUGSIM. Delay is measured from hazard onset to the first persistent departure of the plan, in seconds; NC is the no-collision score averaged within each scenario. $p$ values are McNemar's exact test for the response rate and the paired Wilcoxon signed-rank test for delay and NC.}
\label{tab:hugsim-response}
\small
\setlength{\tabcolsep}{2.8pt}
\renewcommand{\arraystretch}{1.15}
\begin{tabular}{l c c c c c c}
\toprule
& \multicolumn{2}{c}{Responded (\%)} & \multicolumn{2}{c}{Delay (s)} & & \\
\cmidrule(lr){2-3}\cmidrule(lr){4-5}
Tier & w/o & w/ & w/o & w/ & $\Delta$ delay [95\% CI] & Wilcoxon $p$ \\
\midrule
Medium & 72.6 & 71.8 & 3.00 & 3.00 & $+0.00\ [-0.50,+0.38]$ & 0.71 \\
Hard & 57.5 & 56.3 & 2.00 & 2.12 & $+0.12\ [-0.50,+0.50]$ & 0.63 \\
\mbox{Medium+Hard} & 66.2 & 65.4 & 2.75 & 2.88 & $+0.12\ [-0.25,+0.50]$ & 0.58 \\
\midrule
Extreme$^{\dagger}$ & 50.5 & 49.4 & 2.25 & 2.25 & $+0.00\ [-0.50,+0.38]$ & 0.92 \\
\bottomrule
\end{tabular}
\vspace{2pt}
\parbox{\linewidth}{\footnotesize McNemar $p$ for the response rate: 0.84 (Medium), 0.90 (Hard), 0.79 (Medium+Hard), 0.86 (Extreme); NC (w/o $\to$ w/) 0.610$\to$0.607, 0.400$\to$0.405, 0.521$\to$0.517, 0.338$\to$0.335 with $p = 0.87$, 0.82, 0.78, 0.88. $^{\dagger}$In the extreme tier the injected actors are ego-predicting.}
\end{table}

Table~\ref{tab:hugsim-secondary} reports the secondary metrics on the same paired scenarios. Riding comfort, the fraction of frames whose acceleration and jerk stay within the simulator thresholds, improves from 0.900 to 0.938 (Wilcoxon $p < 0.001$), while HDScore and PDMS remain at 0.3127 versus 0.3121 and 0.4558 versus 0.4549 ($p = 0.88$ and $0.81$, respectively). Since HDScore multiplies the per-frame score by route completion, its stability shows that the comfort gain is not obtained by driving less of the route.

\begin{table}[t]
\centering
\caption{Secondary closed-loop metrics on the same paired scenarios. Comfort is the fraction of frames whose acceleration and jerk stay within threshold; HDScore and PDMS follow the HUGSIM definitions. $p$ values are the paired Wilcoxon signed-rank test.}
\label{tab:hugsim-secondary}
\small
\setlength{\tabcolsep}{6pt}
\renewcommand{\arraystretch}{1.15}
\begin{tabular}{l c c c}
\toprule
Metric & w/o & w/ & $p$ \\
\midrule
Comfort & 0.900 & 0.938 & $<0.001$ \\
HDScore & 0.3127 & 0.3121 & 0.88 \\
PDMS    & 0.4558 & 0.4549 & 0.81 \\
\bottomrule
\end{tabular}
\end{table}

\end{document}

%% file: math_commands.tex
\usepackage{amsmath,amsfonts,bm}

\def\eqref#1{equation~\ref{#1}}

\def\1{\bm{1}}

\DeclareMathAlphabet{\mathsfit}{\encodingdefault}{\sfdefault}{m}{sl}
\SetMathAlphabet{\mathsfit}{bold}{\encodingdefault}{\sfdefault}{bx}{n}

